\documentclass[letterpaper,journal]{IEEEtran}
\usepackage[T1]{fontenc}
\usepackage{newtxtext,newtxmath}
\usepackage{amsmath,bm}
\usepackage{graphicx,booktabs,array,multirow}
\usepackage{tikz}
\usetikzlibrary{positioning,arrows.meta,calc,fit,backgrounds,shapes.geometric}
\usepackage{xcolor}
\usepackage{cite}
\usepackage{algorithm,algpseudocode}
\usepackage{url}
\usepackage[colorlinks=true,linkcolor=blue,citecolor=blue,urlcolor=blue]{hyperref}
\newtheorem{proposition}{Proposition}
\newenvironment{proof}{\par\noindent\textit{Proof.}\ }{\hfill$\square$\par}
\newcommand{\DAIM}{DAIM}
\newcommand{\DAIMG}{DAIM-G}
\newcommand{\FULL}{FULL}
\newcommand{\clip}{\operatorname{clip}}
\newcommand{\Hist}{\mathcal H}
\newcommand{\Grid}{\mathcal S}
\newcommand{\Pairs}{\mathcal P}
\newcommand{\Reuse}{\mathcal R}
\newcommand{\Op}{\mathcal O}
\graphicspath{{figures/}}
\title{Incremental Observation Opportunity Generation for Rolling Satellite Scheduling of Moving Vessels}
\author{He Wang, Yeye Liu, Jingbo Huang, Lining Liu \IEEEmembership{Member,~IEEE}, Junyu Wu \IEEEmembership{Member,~IEEE}, \\  Yanjie Song \IEEEmembership{Senior Member,~IEEE} and Xinwei Wang \IEEEmembership{Member,~IEEE}
	\thanks{This research was jointly funded by National Natural Science Foundation of China (62603632, 72501042, 62373117, 62503128, 62403158, 62573150) and  Hainan Provincial Natural Science Foundation of China (626QN0688). (Corresponding
		author: Junyu Wu, Yanjie Song and Xinwei Wang)
		
		He Wang, Junyu Wu and Lining Liu are with the College of Intelligent Science and Engineering, Harbin Engineering University, Harbin 150001, China (e-mail: wangheu@yeah.net, liningliu@163.com, wujunyu@hrbeu.edu.cn).
		
		Yeye Liu is with the School of Electrical and Control Engineering, North University of China, Taiyuan 030051, China (e-mail: 20240042@nuc.edu.cn).
		
		Jingbo Huang is with Hunan Police Academy, Changsha 410138, China (e-mail: huangjingbo\_1994@163.com).		
		
		Yanjie Song is with the School of Information Science and Technology, Dalian Maritime University, Dalian 116026, China (e-mail: songyj\_2017@163.com).
		
		Xinwei Wang is with the School of Engineering and Materials Science, Queen Mary University of London, London E1 4NS, UK (e-mail: xinwei.wang@qmul.ac.uk).	
	}
}

\begin{document}
	\maketitle
	\begin{abstract}
		Rolling-horizon satellite scheduling for moving vessels requires observation opportunities to be updated as automatic identification system (AIS) reports and imaging requests change. This letter develops dependency-aware incremental maintenance (DAIM) for geometric visibility windows and request-constrained execution envelopes. Pair-specific dependency signatures identify visibility states requiring recomputation, while compatible pairs reuse cached evaluations at shared absolute timestamps. Under consistent deterministic prediction, propagation, sampling, and refinement, DAIM produces the same opportunities as full recomputation within the discrete geometric model. Experiments using AIS-based orbital replay show that the batch observation-opportunity generator (DAIM-G) reduces runtime by 86.03\%--97.78\% relative to two adapted interpolation methods. With matched preprocessing, the complete DAIM pipeline reduces update runtime by 4.07\% while maintaining identical candidate opportunities.
	\end{abstract}
	
	\section{Introduction}
	
	\IEEEPARstart{E}{arth} observation satellite scheduling involves task selection, satellite assignment, and acquisition sequencing within limited observation windows, subject to temporal, maneuvering, and onboard resource constraints~\cite{wang2021review}. For maritime moving targets, learning-assisted optimization has been investigated for satellite observation scheduling~\cite{wang2027iqaco}. A learning-guided evolutionary framework has been developed for heterogeneous satellite scheduling with adjustable preferences~\cite{wang2026epo}. Reinforcement learning has also been incorporated into adaptive search for agile satellite scheduling~\cite{huang2025rldbo}. These studies rely on candidate satellite--target observation intervals for schedule construction.

\begin{figure*}[t]
	\centering
	\resizebox{0.95\textwidth}{!}{%
\definecolor{daimSea}{RGB}{216,236,248}
\definecolor{daimOceanInk}{RGB}{56,111,149}
\begin{tikzpicture}[x=1cm,y=1cm,>=Latex,
  every node/.style={font=\fontsize{8.3}{9.6}\selectfont},
  stage/.style={draw=daimOceanInk!75!black,fill=daimSea!23!white,rounded corners=1.2pt,
    align=center,text width=6.25cm,inner xsep=4pt,inner ysep=3pt,
    minimum height=.65cm,outer sep=0pt},
  arrow/.style={-{Latex[length=1.8mm,width=1.25mm]},
    draw=daimOceanInk,line width=.75pt},
  pics/satellite/.style={code={
    \filldraw[draw=black!90,fill=black!84,line width=.55pt]
      (-.17,-.17) rectangle (.17,.17);
    \filldraw[draw=black!90,fill=black!72,line width=.5pt]
      (-.78,-.14) rectangle (-.27,.14);
    \filldraw[draw=black!90,fill=black!72,line width=.5pt]
      (.27,-.14) rectangle (.78,.14);
    \draw[black!85,line width=.6pt] (-.27,0)--(-.17,0) (.17,0)--(.27,0);
    \foreach \xx in {-.61,-.44,.44,.61}
      {\draw[white!85!black,line width=.23pt] (\xx,-.12)--(\xx,.12);}
    \draw[white!75!black,line width=.25pt] (-.76,0)--(-.29,0) (.29,0)--(.76,0);
  }}]

\path[use as bounding box] (0,0) rectangle (17.5,7.00);

\node[anchor=west,font=\bfseries\fontsize{9.2}{10.5}\selectfont]
  at (.12,6.70) {(a) Maritime moving-target observation};
\node[anchor=west,font=\bfseries\fontsize{9.2}{10.5}\selectfont]
  at (9.82,6.70) {(b) Observation opportunities for scheduling};
\draw[gray!35,line width=.45pt] (9.47,.24)--(9.47,6.82);

\fill[daimSea] (.22,.56) rectangle (9.19,2.30);
\draw[daimOceanInk,line width=.7pt] (.22,2.30)--(9.19,2.30);
\foreach \xx in {.55,1.03,1.51,7.75,8.23,8.71}
  {\draw[daimOceanInk!55,line width=.38pt]
     (\xx,.83) .. controls +( .10,.055) and +(-.10,-.055) .. +( .25,0);}
\node[anchor=west,text=blue!60!black,font=\fontsize{8}{9}\selectfont]
  at (.43,2.08) {Sea surface};

\fill[daimSea!40!white] (2.12,4.86)--(4.82,.95)--(6.95,.95)--cycle;
\draw[daimOceanInk!42,line width=.5pt] (2.12,4.86)--(4.82,.95)
   (2.12,4.86)--(6.95,.95);
\fill[gray!11] (7.04,4.94)--(5.13,.95)--(8.60,.95)--cycle;
\draw[black!30,line width=.5pt] (7.04,4.94)--(5.13,.95)
   (7.04,4.94)--(8.60,.95);

\draw[->,black!55,densely dashed,line width=.65pt]
  (.52,4.89) .. controls (3.0,5.94) and (6.60,5.96) .. (9.09,4.92);
\node[text=black!70] at (4.80,5.99) {Orbital motion};
\pic at (2.12,4.86) {satellite};
\pic at (7.04,4.94) {satellite};
\node[anchor=east] at (1.18,4.83) {$s_1$};
\node[anchor=west] at (7.92,4.93) {$s_2$};

\draw[gray!70,densely dashed,line width=.45pt] (2.12,4.62)--(2.12,3.43);
\draw[->,blue!65!black,line width=.65pt]
  (2.12,3.91) arc[start angle=-90,end angle=-35,radius=.72];
\node[anchor=west,text=blue!65!black] at (3.01,4.17) {Agile pointing};
\draw[blue!55!black,densely dashed,line width=.52pt]
  (2.12,4.86)--(6.15,1.20);
\draw[gray!75,densely dashed,line width=.52pt]
  (7.04,4.94)--(6.15,1.20);

\draw[blue!63!black,line width=.88pt]
  (.68,1.42) .. controls (1.60,1.43) and (2.28,1.46) .. (3.10,1.47);
\foreach \xx/\yy in {.68/1.42,1.29/1.43,1.89/1.45,2.48/1.46}
  {\fill[blue!65!black] (\xx,\yy) circle (1.48pt);}
\node[anchor=west,text=blue!65!black,font=\fontsize{8}{9}\selectfont]
  at (.38,.30) {Available AIS history};
\begin{scope}[shift={(3.10,1.47)}]
  \filldraw[fill=gray!20,draw=black!85,line width=.7pt]
    (-.37,0)--(.37,0)--(.24,-.17)--(-.29,-.17)--cycle;
  \filldraw[fill=white,draw=black!85,line width=.55pt]
    (-.13,0) rectangle (.13,.18);
  \draw[black!85,line width=.55pt] (0,.18)--(0,.29);
\end{scope}
\node at (3.15,.91) {Vessel $j$ at $c_k$};

\draw[gray!75,dashed,line width=.78pt]
  (3.46,1.48) .. controls (4.90,1.93) and (6.70,1.98) .. (8.67,1.98);
\draw[blue!72!black,dashed,->,line width=.94pt]
  (3.46,1.47) .. controls (4.87,1.48) and (5.90,1.24) .. (8.58,1.04);
\draw[gray!72,fill=white,line width=.65pt] (6.15,1.96) circle (1.8pt);
\begin{scope}[shift={(6.15,1.20)},rotate=-5]
  \filldraw[fill=blue!19,draw=blue!75!black,line width=.7pt]
    (-.30,0)--(.30,0)--(.18,-.13)--(-.24,-.13)--cycle;
  \filldraw[fill=white,draw=blue!75!black,line width=.5pt]
    (-.10,0) rectangle (.10,.13);
\end{scope}
\node[anchor=east,text=gray!80!black,font=\fontsize{8}{9}\selectfont,
  fill=white,inner sep=1.1pt] at (8.93,2.56) {Previous forecast};
\node[anchor=east,text=blue!76!black,font=\fontsize{8}{9}\selectfont]
  at (8.93,.33) {Updated forecast};
\node[font=\fontsize{8}{9}\selectfont,text=blue!76!black]
  at (6.20,.72) {$\hat{\boldsymbol x}_{j,k}(t)$};

\node[stage,minimum height=.90cm,anchor=north] (inputs) at (13.55,6.44)
  {Available AIS / released requests\\Orbit / sensor geometry};
\node[stage,minimum height=.90cm,draw=daimOceanInk,fill=daimSea!65!white,
  below=.28cm of inputs] (maint)
  {\textbf{DAIM}\\Update observation opportunities};
\node[stage,minimum height=2.68cm,below=.28cm of maint]
  (envbox) {};
\node[stage,minimum height=.90cm,draw=black!55,fill=gray!7,
  below=.28cm of envbox] (sched)
  {\textbf{Agile satellite scheduling}\\Task selection, assignment, and sequencing};

\draw[arrow] (inputs.south)--(maint.north);
\draw[arrow] (maint.south)--(envbox.north);
\draw[arrow] (envbox.south)--(sched.north);

\begin{scope}[shift={(envbox.center)}]
  \node[font=\bfseries\fontsize{8.5}{9.6}\selectfont] at (0,1.06)
    {Request-constrained execution envelopes};
  \foreach \yy in {.54,-.11,-.75}
    {\draw[gray!35,line width=.42pt] (-1.41,\yy)--(3.11,\yy);}
  \node[anchor=east] at (-1.57,.54) {Visibility $W$};
  \node[anchor=east] at (-1.57,-.11) {Request $R_q$};
  \node[anchor=east] at (-1.57,-.75) {Envelope $E$};

  \draw[line width=2.3pt,black!75] (-1.11,.54)--(2.92,.54);
  \draw[line width=2.3pt,orange!70!black] (-.41,-.11)--(2.21,-.11);
  \draw[line width=2.6pt,blue!72!black] (-.41,-.75)--(2.21,-.75);
  \foreach \xx/\mathlab in {-1.11/a,2.92/b}
    {\draw[black!80,line width=.50pt] (\xx,.45)--(\xx,.63);
     \node[above=1.1pt] at (\xx,.65) {$\mathlab$};}
  \foreach \xx/\mathlab in {-.41/e_q,2.21/\ell_q}
    {\draw[black!75,line width=.48pt] (\xx,-.20)--(\xx,-.02);
     \node[above=1.1pt] at (\xx,0) {$\mathlab$};}
  \foreach \xx/\mathlab in {-.41/L,2.21/U}
    {\draw[black!80,line width=.48pt] (\xx,-.84)--(\xx,-.66);
     \node[below=2pt] at (\xx,-.85) {$\mathlab$};}
  \node[font=\fontsize{8.2}{9.2}\selectfont] at (.94,-1.17)
    {$d_q\le U-L\,,\quad \mathcal O_k:\ (s,j,q,[L,U])$};
\end{scope}
\end{tikzpicture}%
	}
	\caption{Observation opportunity generation: (a) satellite--vessel geometry and trajectory updates; (b) request-constrained execution envelopes for scheduling.}
	\label{fig:scene}
\end{figure*}
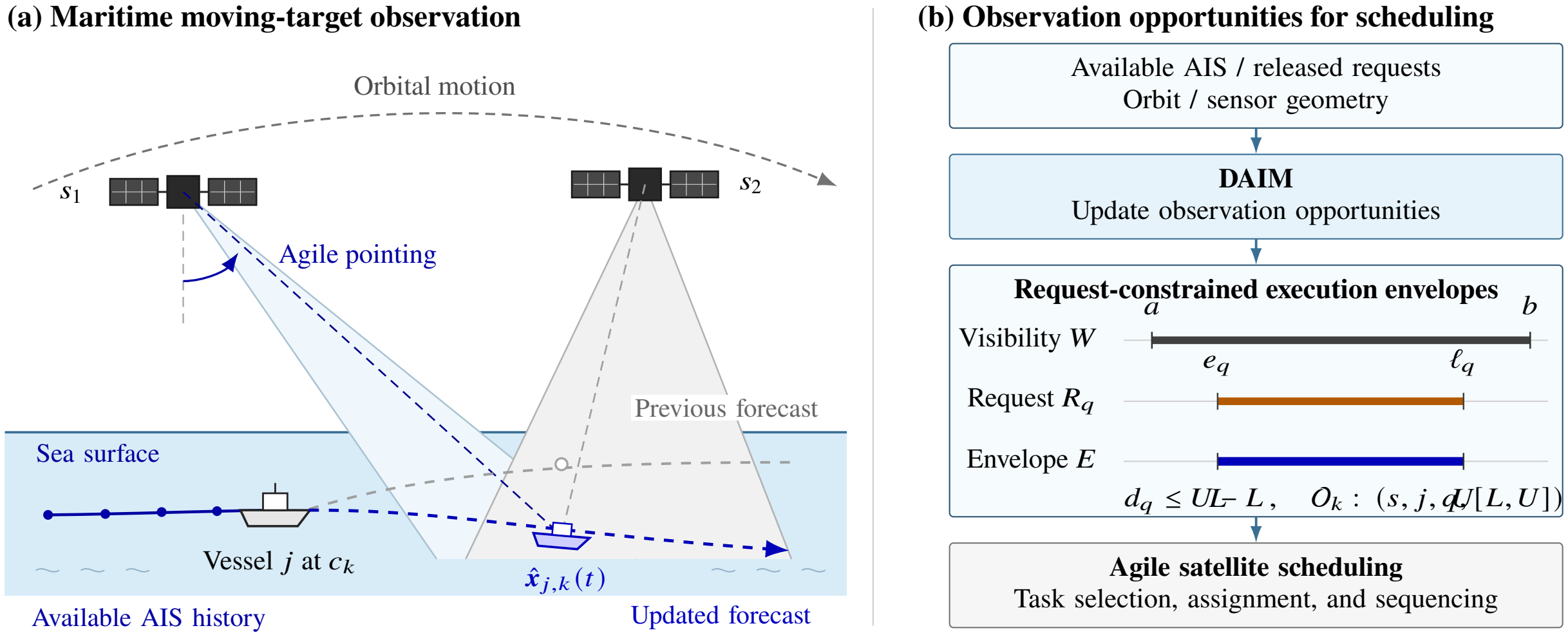

	Standardized modeling and evaluation of Earth observation satellite scheduling scenarios have been investigated through the EOS-Bench benchmark~\cite{yin2026eosbench}. In rolling-horizon scheduling, the planning interval advances at successive decision epochs as new target information and imaging requests become available. For moving vessels, trajectory prediction and satellite access geometry determine geometric visibility windows, as illustrated in Fig.~\ref{fig:scene}(a). DAIM updates these windows and constructs request-constrained execution envelopes for subsequent scheduling, as shown in Fig.~\ref{fig:scene}(b). New AIS reports modify predicted vessel positions, while request updates and advancing planning horizons change the required observation intervals. Successive planning cycles can therefore share geometric inputs and sampling timestamps.

	AIS-based trajectory analysis supports vessel route prediction~\cite{pallotta2013ais}, satellite-aided vessel detection~\cite{fridman2019}, and maritime monitoring assessment~\cite{li2024}. Satellite visibility intervals have been computed using self-adaptive Hermite interpolation~\cite{han2017}, adaptive interpolation with vertex protection~\cite{li2022}, and visibility-root analysis for low Earth orbit constellations~\cite{feng2025}. A metamodeling-based framework has also been developed for rapid onboard satellite visibility prediction~\cite{wang2019visibility}. These methods primarily compute access intervals for specified orbital and target states. In rolling scheduling, successive planning cycles can share geometric states and absolute sampling timestamps, leading to repeated visibility evaluations when the full interval is recomputed. Dependency-tracked computation supports the reuse of previously evaluated results when their underlying inputs remain unchanged~\cite{acar2006adaptive}. The remaining problem is to identify reusable satellite--vessel pairs and visibility samples as AIS histories, imaging requests, and planning horizons change.

	This letter develops dependency-aware incremental maintenance (DAIM) of satellite--vessel visibility windows and request-constrained execution envelopes. The method classifies pair-specific dependencies, retains compatible visibility samples at identical timestamps, and reconstructs current opportunities from the updated states. We derive sufficient conditions for equivalence to full recomputation within the discrete visibility model and evaluate generation accuracy and incremental maintenance efficiency using AIS-based orbital replay. The output consists of candidate execution intervals for downstream satellite scheduling.
	
	\section{Problem Formulation}
	\subsection{AIS-Conditioned Prediction and Access Geometry}
	
	The generation of satellite observation opportunities requires predicted vessel positions and satellite states over the planning horizon. At planning cutoff $c_k$, the trajectory of vessel $j$ is predicted from AIS reports available no later than $c_k$:
	\begin{equation}
		\begin{aligned}
			\Hist_{j,k}&=\{z_i: j_i=j,\;t_i\le c_k\},\\
			\hat{\boldsymbol x}_{j,k}(t)&=f_{\theta}(\Hist_{j,k},t),\qquad t>c_k.
		\end{aligned}
		\label{eq:history}
	\end{equation}
	
	Here, $i$ indexes AIS reports, while $z_i$, $j_i$, and $t_i$ denote the report, associated vessel identifier, and timestamp, respectively. The set $\Hist_{j,k}$ contains the AIS history of vessel $j$ available at planning cutoff $c_k$, where $k$ indexes planning cycles. The variable $t$ denotes the prediction time, and $f_\theta$ represents the deterministic constant-velocity (CV) predictor with parameter configuration $\theta$, implemented in a local WGS-84 east--north--up (ENU) frame. Predicted sea-surface positions are expressed in the International Terrestrial Reference System (ITRS). Satellite states are obtained from fixed orbital elements using SGP4 in Skyfield and transformed from the propagation output frame to ITRS before geometric evaluation. The computation uses UTC timestamps, radians, and meters.

	At evaluation time $t$, let $\boldsymbol\rho(t)=\hat{\boldsymbol x}_{j,k}(t)-\boldsymbol r_s(t)$ be the satellite-to-target vector in ITRS, and let $\boldsymbol w(t)=-R_j(t)\boldsymbol\rho(t)$ be the target-to-satellite vector in the local ENU frame, where $R_j(t)$ maps ITRS coordinates to the ENU frame at the predicted vessel position.
	The target elevation $e$ and geocentric off-nadir angle $\alpha$ are
	\begin{align}
		e&=\operatorname{atan2}(w_U,\sqrt{w_E^2+w_N^2}),\nonumber\\
		\alpha&=\arccos\!\left(\frac{-\boldsymbol r_s}{\|\boldsymbol r_s\|}
		\cdot\frac{\boldsymbol\rho}{\|\boldsymbol\rho\|}\right),
		\label{eq:angles}
	\end{align}
	Sensor $s$ is represented by a full angular field of view $f_s$ and an admissible boresight off-nadir interval $[\beta_s^-,\beta_s^+]$, with unrestricted azimuth. The closest admissible boresight angle is $\beta_s^*=\clip(\alpha,\beta_s^-,\beta_s^+)$. The sampled access indicator is
	\begin{equation}
		v_{sj,k}(t)=\mathbf1[e\ge e_{\min}-\eta]\,
		\mathbf1[|\alpha-\beta_s^*|\le f_s/2+\eta],
		\label{eq:visibility}
	\end{equation}
	where $\eta$ is the numerical angular tolerance and $e_{\min}$ is the minimum target elevation. The two factors impose horizon and sensor field-of-regard conditions. The indicator describes geometric access with free azimuth; it does not impose slew, illumination, weather, or onboard resource constraints.
	
	For planning horizon length $H$, the evaluation interval begins after $c_k$ and ends at $h_k\le c_k+H$; request expiration can restrict the interval evaluated. Equation~\eqref{eq:visibility} is evaluated on an ordered coarse grid $\Grid_k$, followed by deterministic boundary refinement to obtain geometric visibility windows $W=[a,b]$. Grid spacing and refinement tolerance define the numerical window-generation model.
	
	\subsection{Request-Constrained Execution Envelopes}
	Each released request $q$ identifies a vessel, eligible sensors, a permissible observation interval $[e_q,\ell_q]$, and a required acquisition duration $d_q>0$. For a geometric window $W=[a,b]$, the request-constrained execution envelope is
	\begin{equation}
		\label{eq:envelope}
		\begin{gathered}
			L=\max(a,e_q,\min\mathcal S_k),\quad
			U=\min(b,\ell_q,h_k),\\
			E_{sjq,k}=[L,U].
		\end{gathered}
	\end{equation}
	
	The envelope yields a candidate opportunity only when its duration accommodates the acquisition:
	\begin{equation}
		U-L\ge d_q;\qquad t_{\rm start}\in[L,U-d_q].
		\label{eq:duration}
	\end{equation}

	Figure~\ref{fig:scene}(b) illustrates the geometric visibility window $W$, request interval $R_q$, and resulting execution envelope $E_{sjq,k}=[L,U]$. The corresponding admissible start-time interval is $[L,U-d_q]$. Interval comparisons use integer microseconds; request priority and inter-observation constraints are handled in the downstream scheduler.

	\section{Dependency-Aware Incremental Maintenance}
	\subsection{Dependency Representation}
	For each satellite--vessel pair $p=(s,j)$, DAIM records a dependency signature
	\begin{equation}
		\Sigma_{p,k}=(B_{j,k},G_{s,k},b_{j,k},C_k),
		\label{eq:signature}
	\end{equation}
	Here $B_{j,k}$ identifies the AIS history and predictor configuration; $G_{s,k}$ identifies orbital elements, propagation settings, and sensor geometry; $b_{j,k}$ identifies the request-to-vessel binding; and $C_k$ contains common geometry and numerical-sampling settings. Content hashes link these inputs to cached coarse-grid visibility states.
	
	New pairs and those with modified trajectories, bindings, or satellite geometry are evaluated on the full current grid. A change confined to request timing or eligibility requires envelope reconstruction but does not invalidate otherwise compatible geometric states. Removed pairs are omitted from the updated candidate set.
	
	A missing compatible predecessor, altered global settings, or nonoverlapping or phase-incompatible grids triggers full recomputation. Pairs lacking valid predictions or rejected by conservative horizon screening produce no candidate windows.
	
	\subsection{Temporal Overlap Reuse}
	Let $M_k=\Grid_{k-1}\cap\Grid_k$ denote the exact intersection of absolute timestamps on consecutive coarse grids, and let $\Reuse_k$ denote pairs with unchanged numerical and physical dependencies. DAIM assembles current coarse-grid visibility flags as
	\begin{equation}
		\widetilde v_{p,k}(t)=
		\begin{cases}
			v_{p,k-1}(t),&p\in\Reuse_k,\ t\in M_k,\\
			v_{p,k}(t),&\text{otherwise}.
		\end{cases}
		\label{eq:reuse}
	\end{equation}
	Visibility is evaluated anew at current timestamps not contained in the compatible cache, including irregular grid endpoints.
	
	The cache retains sampled flags at their timestamps, including samples from intervals subsequently excluded by duration filtering. Boundary refinement and center-point evaluations use current inputs. Algorithm~\ref{alg:daim} gives the update procedure.
	
	\begin{algorithm}[t]
		\caption{Dependency-Aware Opportunity Maintenance}
		\label{alg:daim}
		\footnotesize
		\begin{algorithmic}[1]
			\Require Current cutoff-limited inputs $\mathcal I_k$; previous cache $\mathcal K_{k-1}$
			\Ensure Opportunity set $\Op_k$ and next cache $\mathcal K_k$
			\State $\Op_k\gets\varnothing$; build current pairs $\Pairs_k$ and grid $\Grid_k$
			\If{prior state, settings, or grid phase incompatible, or no overlap}
			\State \Return \Call{FullGenerateAndCache}{$\mathcal I_k$}
			\EndIf
			\State Batch-predict targets and propagate satellites
			\State Perform current conservative Earth-access screening
			\State Compare~\eqref{eq:signature}; obtain $\Reuse_k$ and $M_k$
			\For{each $p\in\Pairs_k$}
			\If{prediction unavailable or pair pruned}
			\State Record current status; \textbf{continue}
			\EndIf
			\State Reconstruct ordered flags using~\eqref{eq:reuse}
			\State Reconstruct windows with the current evaluator
			\State Construct eligible candidates via~\eqref{eq:envelope}--\eqref{eq:duration} with the current evaluator; append them to $\Op_k$
			\EndFor
			\State Build current IDs, provenance, index, and $\mathcal K_k$
			\State \Return $(\Op_k,\mathcal K_k)$
		\end{algorithmic}
	\end{algorithm}
	
	\subsection{Equivalence Analysis}
	\begin{proposition}
		\label{prop:equivalence}
		Suppose that (i) the previous cache contains the exact coarse-grid flags produced by full evaluation; (ii) for each reusable pair, the current and cached predictors, orbital states, coordinate transformations, and sensor parameters yield identical visibility flags at every shared absolute timestamp; and (iii) DAIM and full recomputation use identical current-grid rules, deterministic boundary refinement, request filtering, and output construction. Then DAIM and full recomputation produce identical observation-opportunity records for the current discrete model.
	\end{proposition}
	\begin{proof}
		For any reusable $p$ and $t\in M_k$, assumption (ii) gives $v_{p,k-1}(t)=v_{p,k}(t)$. By (i), reused flags equal the current fully evaluated flags; every other timestamp is evaluated with current inputs. Consequently, both methods obtain the same ordered current flag sequence. Assumption (iii) then yields identical refined windows and, through~\eqref{eq:envelope}--\eqref{eq:duration}, identical request-linked envelopes and records. Nonreusable pairs are recomputed, completing the result.
	\end{proof}
	
	Initialization by full generation establishes the cache condition in assumption (i), which is preserved after each update. Dependency signatures identify reuse candidates; exact agreement of the corresponding sampled states is the condition that establishes output equivalence.
	
	\subsection{Computational Cost}
	Each update still requires current trajectory prediction, orbit propagation, horizon screening, and reconstruction. The elapsed time can be partitioned as
	\begin{equation}
		T_{\rm inc}=T_{\rm batch/prune}+T_{\rm fresh\ vis}
		+T_{\rm refine/rebuild}+T_{\rm manage}.
		\label{eq:cost}
	\end{equation}
	
	Reuse directly reduces the number of newly evaluated coarse-grid visibility states, while the other processing stages remain in the maintenance pipeline.

	Both full recomputation (FULL) and DAIM share preprocessing of AIS histories, sampling grids, and configuration hashes. Within each call, the implementation reuses target positions, surface normals, and ENU transformations across satellites through exact floating-point cache keys. The matched implementation isolates the additional benefit of incremental visibility-state reuse.
	
	\section{Experimental Evaluation}
	\subsection{Data and Geometric Configuration}

	The experiments use MarineCadastre/NOAA AIS records from June 1 and 2, 2023~\cite{noaa2023}. Six scenarios with separate vessel allocations are constructed for each date. For every scenario, updates 1, 3, and 5 of six consecutive one-minute planning cycles are timed, yielding 36 measured updates across 12 scenario clusters. The two dates are evaluated separately to examine numerical consistency and runtime performance across distinct AIS input sets. Scenario selection precedes runtime and window-quality evaluation.

	The observed AIS trajectories and their relative timestamps are replayed at representative satellite-element epochs. Eight orbital sources and their epoch offsets are recorded for each case. This configuration evaluates geometric computation on observed vessel tracks under replayed, rather than contemporaneous, orbital conditions. Table~\ref{tab:settings} lists two idealized angular-envelope configurations, labeled optical and synthetic aperture radar (SAR), used for geometric evaluation.
	
	\begin{table}[t]
		\caption{Fixed compact evaluation settings}
		\label{tab:settings}\centering\footnotesize
		\begin{tabular}{@{}ll@{}}\toprule
			Item & Setting\\\midrule
			AIS dates / scenario clusters & 2 / 12\\
			Measured rolling cycles & $2\times6\times3=36$\\
			Targets / representative orbits & 3--4 per scenario / 8\\
			Planning horizon / update cadence & up to 1800 s / 60 s\\
			Coarse grid / angular tolerance & 10 s / $10^{-12}$ rad\\
			Optical $(f,\beta^-,\beta^+)$ & $(0.10,0,0.96)$ rad\\
			SAR $(f,\beta^-,\beta^+)$ & $(0.20,0.30,0.85)$ rad\\
			Maintenance / generator refinement & 0.25 s / 0.001 s\\
			Warmup / measured repetitions & 1 / 3 per method and cycle\\
			Cluster bootstrap & 2000 resamples\\\bottomrule
		\end{tabular}
	\end{table}
	
	Two experiments evaluate observation-opportunity generation and rolling incremental maintenance. The batch observation-opportunity generator within \DAIM{}, denoted as \DAIMG{}, is compared with two adapted interpolation-based methods under identical CV prediction, orbit propagation, access geometry, and request-filtering settings. The maintenance experiment compares the complete \FULL{} and \DAIM{} pipelines, including dependency checks, cache management, computation provenance, and index construction. The two experiments use the boundary-refinement tolerances in Table~\ref{tab:settings}.
	
	The comparison methods are self-adaptive Hermite interpolation (SHI)~\cite{han2017} and adaptive interpolation with vertex protection (AIVP)~\cite{li2022}. Both interpolation procedures are adapted from their original visibility settings to the same moving-target access function; the fixed-site interval-shrinking component of SHI is not included. Both use a dimensionless scalar interpolation tolerance of $10^{-3}$. AIVP uses a 1-s vertex-search step. SHI uses fourth-derivative-based step selection, an initial step of 100 s, a relative step tolerance of 0.1, and finite-difference derivatives with 0.1-s spacing.
	
	\subsection{Reference Construction and Timing Protocol}
	Generation accuracy is assessed using independently evaluated 1-s and 0.5-s reference grids with 1-ms boundary refinement; finer 0.25-s and 0.125-s grids are used when required by the convergence check. All 36 cases meet this criterion. Windows are matched by satellite--vessel identity and temporal overlap. Reported metrics include missed and extra windows, temporal intersection-over-union (tIoU) between generated and reference windows, and the maximum sum of absolute start- and end-time errors among matched windows. Unmatched reference intervals contribute zero tIoU; cases without reference windows are reported as not applicable.
	
	Maintenance outputs are compared with newly computed \FULL{} results outside the timing interval. Each repetition restores the same predecessor cache. Methods are executed serially in rotated order, with one warmup and three timed repetitions. Timing includes cache management but excludes file loading, independent reference computation, equality checks, and disk output. Let $m_{i,a}$ be the median time of method $a$ on update $i$, and define the aggregate time $T_a=\sum_i m_{i,a}$. The corresponding speedup and runtime reduction are
	\begin{equation}
		S_{m|b}=\frac{T_b}{T_m},\qquad
		R_{m|b}=100\!\left(1-\frac{T_m}{T_b}\right)\ \%.
		\label{eq:speedup}
	\end{equation}

Confidence intervals are estimated by paired cluster
bootstrap resampling of scenario/trajectory
bundles~\cite{fuller2026cross}.
 Experiments run on Windows x86-64 with Python 3.11.9 and Skyfield 1.55; BLAS and Polars are configured to use a single thread during runtime measurements.
	
	\begin{figure}[t]
		\centering\includegraphics[width=\columnwidth]{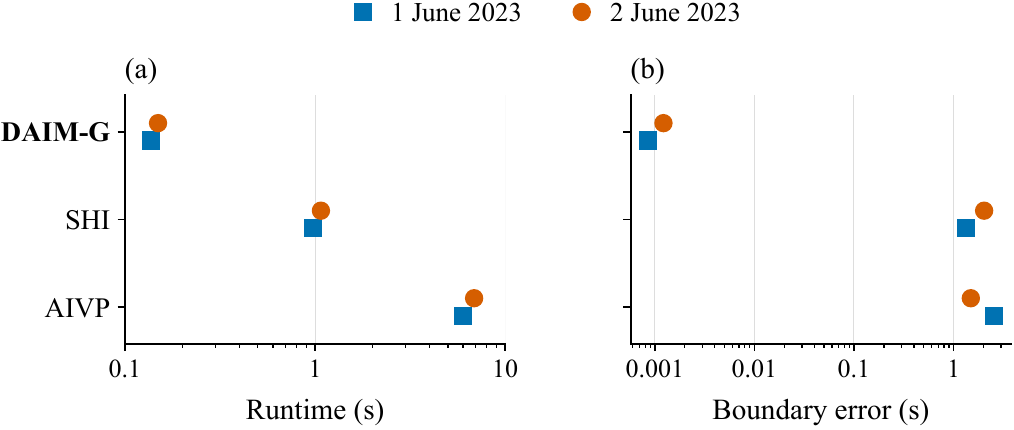}
		\caption{Generation runtime and boundary errors of DAIM-G, SHI, and AIVP.}
		\label{fig:generation}
	\end{figure}
	
	\section{Results and Discussion}
	\subsection{Generation Accuracy and Efficiency}
	Figure~\ref{fig:generation} and Table~\ref{tab:generation} summarize the 36 generation cycles. All three methods recover the 63 reference windows and 57 request-linked opportunities without missing or extra records. \DAIMG{} requires 5.1468 s in aggregate, with tIoU of 0.9999983. Compared with the adapted SHI and AIVP cores, it reduces runtime by 86.03\% and 97.78\%, corresponding to speedups of $7.16\times$ and $44.99\times$, respectively.

	The maximum combined boundary errors of SHI and AIVP are 2.028 s and 2.531 s, respectively, compared with 1.221 ms for DAIM-G. These errors affect the temporal bounds of the admissible acquisition interval in~\eqref{eq:duration}. For requests whose available duration is close to the required acquisition time, boundary deviations may change whether a candidate opportunity satisfies the duration constraint. The finer boundary estimates therefore provide a more consistent numerical basis for constructing request-linked observation opportunities.

	\begin{table}[t]
		\caption{Generation accuracy and runtime relative to DAIM-G}
		\label{tab:generation}\centering\footnotesize
		\begin{tabular}{@{}lrrrr@{}}\toprule
			Method & Total (s) & tIoU & Error (s) & Gain (\%)\\\midrule
			DAIM-G & 5.1468 & 0.9999983 & 0.001221 & --\\
			SHI & 36.8350 & 0.9975628 & 2.027795 & 86.03\\
			AIVP & 231.5653 & 0.9975492 & 2.530646 & 97.78\\\bottomrule
		\end{tabular}
	\end{table}
	
	SHI requires 68,407 geometric evaluations, compared with 209,996 for the batched scan, but makes 55,663 orbit-interface calls, compared with 1,772 for \DAIMG{}. AIVP additionally searches for local extrema at fixed steps. The runtime difference therefore reflects both the numerical evaluation strategy and the cost of repeated propagation-interface calls. Batching amortizes this overhead across the sampled timestamps.
	
	\subsection{Update Consistency and Runtime Reduction}
	All timed \DAIM{} updates match independently recomputed \FULL{} outputs. Across 72 cross-version checks, the implementations also agree on visibility windows, request-linked opportunities, pair records, and window boundaries, consistent with Proposition~\ref{prop:equivalence}.

	With identical shared preprocessing, the final \FULL{} and \DAIM{} pipelines require 12.7291 s and 12.2114 s in aggregate, equivalent to 0.3536 s and 0.3392 s per update. DAIM reduces total runtime by 4.07\%. Its pooled speedup is 1.0424, with a 95\% cluster-bootstrap interval of [1.0062, 1.0770]. Speedups for the two AIS dates are 1.0310 [0.9672, 1.0800] and 1.0536 [1.0192, 1.1047], respectively.
	
	\begin{figure}[t]
		\centering\includegraphics[width=\columnwidth]{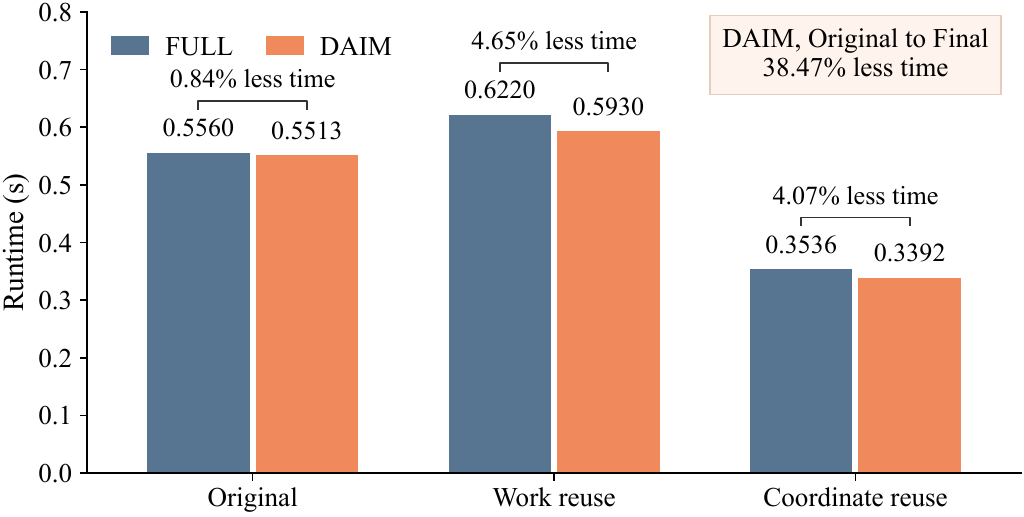}
		\caption{Runtime comparison of FULL vs. DAIM across implementation stages.}
		\label{fig:runtime}
	\end{figure}
	
	\subsection{Preprocessing Efficiency}
	The within-stage runtime reductions in Fig.~\ref{fig:runtime} are 0.84\%, 4.65\%, and 4.07\%. From the initial to the final implementation, DAIM runtime decreases by 38.47\%, while FULL runtime decreases by 36.40\%. These cross-version reductions reflect shared code optimization; within-stage comparisons isolate the additional effect of incremental maintenance.
	
	In one fixed-scenario diagnostic, geodetic-to-Earth-centered, Earth-fixed (ECEF) conversions decrease from 13,089 to 2,953 calls, and AIS-history reads decrease from seven to four. These measurements identify coordinate caching and history reuse as sources of the shared implementation savings.
	
	\subsection{Ablation Analysis and Application Scope}
	An ablation using the earlier implementation yields second-date runtime reductions of 1.21\% compared with global cache invalidation and 1.95\% compared with disabling temporal-overlap reuse. As indicated by~\eqref{eq:cost}, the incremental gain depends on the number of compatible pairs and shared timestamps; trajectory prediction, propagation, screening, and interval reconstruction still incur processing costs.
	
	The tIoU measures numerical agreement for the same predicted vessel trajectories, rather than the positional accuracy of AIS-based forecasts. The evaluation covers two AIS dates, replayed orbital states, and free-azimuth sensor geometry.

	\section{Conclusion}
	This letter investigated incremental observation-opportunity generation for rolling satellite scheduling of moving vessels. DAIM identifies reusable geometric visibility states through pair-specific dependency signatures and shared absolute timestamps, while preserving equivalence to full recomputation within the specified discrete model. The experiments show that batched visibility evaluation reduces repeated orbit-interface calls, whereas incremental maintenance avoids redundant visibility sampling across planning cycles. The efficiency gain depends on the proportion of reusable satellite--vessel pairs and the temporal overlap between successive planning grids. The resulting framework supports efficient updates of observation opportunities for subsequent satellite scheduling.

\end{document}